# Designing Digital Journalistic Agents: A Three-Country Experiment on Audience Preferences for AI Interlocutors in the News

**Tobias Rohrbach**[1]
**Yulia Kukles**[1]
**Victoria Vziatysheva**[2,3]
**Mykola Makhortykh**[2]

[1] Department of Communication and Media Research, University of Fribourg, Switzerland
[2] Institute of Communication and Media Studies, University of Bern, Switzerland
[3] Department of Communication and Media Research, University of Zürich, Switzerland

**Corresponding author:** Tobias Rohrbach, Bd. de Pérolles 90, 1700 Fribourg, Switzerland, tobias.rohrbach@unifr.ch

**Funding:** Data collection in Switzerland was conducted as part of the project “Algorithm audit of the impact of user- and system-side factors on web search bias in the context of federal popular votes in Switzerland” funded by the Swiss National Science Foundation [105217_215021].

**Competing interests:** The authors declare no competing interest.

**Data and code availability:** The pre-registration, data and analysis code that support the findings of this study are available at https://osf.io/78yuw/overview?view_only=7d1f4afa1a7e4ec19bff48a5d6155b72

**Use of generative AI:** The author(s) used Large Language Models by Anthropic (Claude Opus 4.6 and Claude Opus 5.5) to assist with R code and compilation of replication materials (checked by the authors), survey programming (oTree), and language editing (grammar and spelling check, paraphrasing, summarizing wordy sentences).

## Author contributions (CRediT)

| CRediT role | TR | MM | YK | VV |
| --- | --- | --- | --- | --- |
| Conceptualization | Yes | Yes | Yes | Yes |
| Methodology | Yes | Yes | Yes | Yes |
| Software | Yes | | | |
| Validation | | Yes | Yes | Yes |
| Formal analysis | Yes | | | |
| Investigation | Yes | Yes | Yes | Yes |
| Resources | Yes | | | |
| Data curation | Yes | | | |
| Writing – original draft | Yes | | | |
| Writing – review & editing | | Yes | Yes | Yes |
| Visualization | Yes | | | |
| Supervision | | Yes | | |
| Project administration | Yes | | | |
| Funding acquisition | Yes | Yes | | |

*Note.* TR = Tobias Rohrbach; MM = Mykola Makhortykh; YK = Yulia Kukles; VV = Victoria Vziatysheva.

# Designing Digital Journalistic Agents: A Three-Country Experiment on Audience Preferences for AI Interlocutors in the News

## Abstract

Newsrooms are experimenting with audience-facing artificial intelligence (AI), yet little is known about how such applications, for instance, digital journalistic agents, should be designed. We contrast two alternative logics of expectation transfer: interaction transfer, which carries general principles of human–technology interaction, such as humanlike cues raising social presence, over to journalism, and normative transfer, which applies to AI interlocutors the norms audiences hold toward journalism. A survey experiment in the United States, the United Kingdom, and Switzerland ($N = 4{,}062$) combined a conjoint task on six agent design attributes with a comparison of a text chatbot and an audiovisual persona. Audiovisual agents were chosen less often than text agents (−4.5 to −8.6 percentage points) and elicited less willingness to interact ($d = -0.15$ to $-0.62$). A persona of a real journalist was favored over an anonymous entity, whereas mood-managing and witty agents were penalized, a pattern more consistent with normative transfer. Audiences appear to want human anchoring rather than human likeness from an audience-facing journalistic AI.

Journalism in Western democracies is in the midst of a crisis of trust, relevance, and financial survival. Research points to a growing disconnection between audiences and news media, alongside declining public trust in journalism (Riedl & Eberl, 2022; van Dalen, 2019; Wasserman, 2019). News avoidance has risen markedly (Pérez Altable & Díaz-Noci, 2023; Skovsgaard & Andersen, 2020), and trust in news has declined slightly but persistently across countries (Fletcher et al., 2024). Reconnecting with audiences is widely seen as a central challenge for journalism’s continued relevance and viability (Pignard-Cheynel & Amigo, 2023).

Confronted with these pressures, newsrooms have turned to artificial intelligence (AI) with growing urgency, seeing in automation and generative tools a route to efficiency gains, new revenue, and renewed relevance. The question is therefore no longer whether journalism will use AI but what for. AI applications now span almost the entire journalistic working cycle: from ideation and data analysis through production and editing to distribution and audience analytics (Cools & Diakopoulos, 2024; De-Lima-Santos & Ceron, 2022; European Broadcasting Union [EBU], 2025b; Gutiérrez-Caneda et al., 2023). However, with the prominent exception of research on the use of AI in news recommenders (e.g., Bastian et al., 2021), considerably less is known about AI for direct, audience-facing engagement (Bastian et al., 2026), that is, applications that encourage interaction between news organizations and their audiences. Such applications are meant to attract new audiences through a more conversational, informal relationship (Ford & Hutchinson, 2019; Jones & Jones, 2019).

In this study, we focus on digital journalistic agents: audience-facing AI applications that enable interaction between news consumers and news producers and can help audiences navigate or understand the content that news media provide. We use the term “agent” for a conversational interlocutor rather than for an autonomous system that plans and executes tasks. Such agents range from simple text-based newsbots (Ford & Hutchinson, 2019; Jones & Jones, 2019; Lokot & Diakopoulos, 2016) to synthetic audiovisual anchors (Canavilhas et al., 2025; Tejedor & Vilà, 2021) and, most recently, interactive digital personas of real journalists, such as the Norwegian broadcaster TV 2’s “KI-Kjetil”, which answered roughly 70,000 audience questions about the US election (EBU, 2025a). Industry is thus moving faster than scientific assessment. Yet the pace is uneven: newsroom leaders report hesitancy about implementing more sophisticated audience-facing applications because of persistent accuracy problems (EBU, 2025b). This makes it all the more consequential to know which design choices shape audience acceptance and trust.

Existing studies examine narrowly specified forms of such agents, and, to our knowledge, none has systematically compared the design options available to newsrooms. However, design choices are central to the implementation of journalistic agents. Journalists’ skepticism toward AI-driven and deepfake-adjacent technologies is shaped by concerns over transparency, credibility, and audience trust (Panagopoulos, 2025; Raemy & Puppis, 2025). Bastian et al. (2021) show that core professional values such as diversity, accuracy, and independence are not preserved automatically once journalism is algorithmically mediated but must be deliberately safeguarded in design.

We build on this tension and contrast two alternative logics that differ in the direction in which expectations are transferred. Interaction transfer, drawn from research on social presence, parasocial interaction, anthropomorphism, and technology acceptance, applies general principles of human–technology interaction to a journalistic context: richer humanlike cues (a face, a voice, a name) should make any agent more engaging, and usable, task-fitting interfaces should be viewed as more acceptable. Normative transfer, which we develop below, reverses the direction.

It holds that journalism’s own principles and expectations are decisive and that audiences apply them to AI interlocutors that speak for a news organization; such agents should inform rather than entertain and should be anchored to an accountable human source. We test them in a survey experiment in the United States, the United Kingdom, and Switzerland ($N = 4,062$). In a forced-choice conjoint task, respondents repeatedly chose between agent profiles that varied on six design attributes; in a between-subjects vignette, they evaluated either a text-based chatbot or an audiovisual persona modeled on a journalist.

The article makes three contributions. Empirically, it maps audience preferences across the design space of digital journalistic agents. Theoretically, it contrasts interaction transfer and normative transfer, finds the pattern more consistent with the latter, and shows which features cannot separate them. Practically, it derives design principles that treat the design of an agent as an editorial rather than a technical decision.

# Theoretical Background and Hypotheses

## Design considerations for digital journalistic agents

Design choices for technologies implemented in journalism matter because they embed assumptions about users, uses, and values, and these assumptions then shape practice (Akrich, 1992; Winner, 1980). For audience-facing AI applications, these choices encode what an AI may say and, on whose behalf, relating to decisions about editorial authority, transparency, and accountability (Diakopoulos, 2019; Lewis et al., 2019). Such applications can become a central part of the audience experience, with their features influencing how much trust and reliance individuals place in them (Lee & See, 2004). Studying which design choices audiences accept is therefore a precondition for building AI applications that are both engaging and journalistically credible.

Two logics suggest how audiences evaluate such design choices. Both rest on one mechanism: faced with a new object, audiences draw on expectations formed in a familiar domain and judge the object by whether it meets them, as expectancy violation theory (EVT) describes. EVT holds that people form expectations about communicative behavior from social norms and experience and judge deviations by their valence (better or worse than expected) and by the communicator’s credibility (Burgoon, 2015, as cited in Thomas et al., 2026). We treat these two logics as alternative explanations that can both contribute to the perception of digital journalistic agents.

## Interaction transfer to journalistic AI interlocutors

Audience-facing AI applications, including journalistic agents, allow news consumers to engage with a news organization interactively. Two bodies of work suggest that how such agents look and behave shapes user engagement and acceptance, forming the idea of *interaction transfer*—that is, general principles of how users respond to interactive technology should hold in journalism as in comparable contexts. As responses to AI vary across contexts and tasks, we suggest that the most comparable context is the use of conversational AI for information seeking (Vziatysheva & Kliegl, 2026). The first strand concerns human likeness and social presence. Parasocial interaction theory describes how audiences’ bond with media figures through the illusion of reciprocity (Horton & Wohl, 1956), which an agent answering individual questions makes interactive. The computers-as-social-actors (CASA) paradigm holds that individuals apply interpersonal heuristics to machines (Gambino et al., 2020; Reeves & Nass, 1996), although a recent replication questions this for contemporary technology (Heyselaar, 2023).

Anthropomorphic cues tend to raise trust and engagement through social presence and perceived empathy (Chen, 2021; Li et al., 2023), including for AI newscasters (Choi & Jang, 2026; Kim et al., 2022), but strong human likeness can provoke discomfort or identity threat (Uysal et al., 2022), and the relation between avatar realism, trust, and eeriness is not monotonic (Tao et al., 2025). The second strand concerns usability and task fit: technologies are accepted when useful and easy to use (Venkatesh et al., 2003), and conversational interfaces are judged by how well their modality suits the task (Rzepka et al., 2022; Riefle & Benz, 2024).

In journalism, these mechanisms may meet a countervailing one. Content attributed to AI suffers a small but reliable credibility penalty (Kim et al., 2026; Wang & Huang, 2024) and, as demonstrated in a conjoint experiment by Zoizner et al. (2025), as much reader resistance as cross-cutting partisan sources. Users also tend to be averse to AI where tasks are subjective or require personalization (Qin et al., 2025). Whether an agent feels engaging and whether it is judged credible may therefore diverge.

## Normative transfer to journalistic AI interlocutors

From the perspective of normative transfer, the direction is reversed: journalism’s own principles and expectations are decisive, and audiences apply them to AI objects. Journalism is a normative institution, and audiences expect it to inform accurately, act independently, and remain accountable (Hanitzsch & Vos, 2018; Riedl & Eberl, 2022). We propose that audiences transfer such expectations to AI interlocutors that speak for a news organization, a mechanism we call *normative transfer*. In EVT terms, interaction transfer draws mainly on predictive expectations (what is typical for technology), whereas normative transfer draws on prescriptive ones (what technology ought to be); in journalism, these are the institutional norms described above.

Research on AI in news fits this reading. Waddell (2018) found that news attributed to a machine was judged less credible, partly because machine authors seemed less humanlike and thereby violated readers’ expectations. In interviews in Australia and Germany, Thomas et al. (2026) found that audiences judged generative AI in journalism against normative expectations of journalism as a human-centered practice, with transparency, disclosure, and oversight as conditions of legitimacy. Violations appeared to weigh more where AI displaced authorship and moral judgment, and undisclosed use was read as a moral failing that spilled over to the outlet; positive assessments arose where AI improved accessibility or efficiency without displacing visible human judgment (Thomas et al., 2026). A Chilean conjoint experiment found that human oversight and disclosure, that is, accountability structures tightly associated with journalistic deontology, shaped credibility and outlet choice more strongly than the mere use of generative AI (Valenzuela et al., 2026).

Three general expectations follow. First, such agents should serve journalism’s informing function (a norm of informing). Second, a human should visibly stand behind them, because audiences are more likely to tie ethical responsibility to identifiable people than to AI systems (a norm of human accountability; Thomas et al., 2026). Third, clear functional benefits can produce positive assessments that offset normative penalties (a utility boundary).

## Design dimensions of Digital Journalistic Agents

Six structural dimensions recur across the literature concerning the design of conversational and embodied AI systems. They form the attributes of our conjoint experiment (Table 1).

**Table 1**
*Conjoint Attributes and Levels*

| # | Attribute | Level 1 (reference) | Level 2 | Level 3 |
|---|---|---|---|---|
| 1 | Modality | Textual (like text chat) | Audio (like phone call) | Audiovisual (like video call) |
| 2 | Personification | Anonymous AI entity | Fictional AI agent (“Alex”) | AI persona of a real journalist |
| 3 | Scope | Answers questions only about a specific article | Answers questions about all articles from this news outlet | Answers any news-related question, including those not covered by the outlet |
| 4 | Personalization | Provides the same response to every user | Slightly adapts responses to some of the user’s news preferences | Systematically tailors responses to the user’s individual tastes |
| 5 | Journalistic role | Neutral informer (“I give you the story as facts”) | Mood manager (“I give you an entertaining story”) | Connector (“I help you understand why this story matters”) |
| 6 | Conversation style | Neutral and informative | Warm and informal | Witty and snarky |

*Note.* Levels were randomized independently and with equal probability across the two profiles shown in each of five choice tasks per respondent. The role levels were displayed to respondents as the agent’s “purpose”, without role labels.

First, *modality* (text, audio, or audiovisual) is the most studied dimension. Text-based chatbots are best established in newsrooms and research (Ford & Hutchinson, 2019; Lokot & Diakopoulos, 2016), whereas audiovisual anchors face lower acceptance for serious news than for entertainment (Hu, 2025) and raise concerns about authenticity and ethics (Niu et al., 2026). EVT cuts both ways here: anthropomorphic cues can heighten expectations of social ability (Waddell, 2018), and AI newsreaders provoked affective reactions when they seemed deceptive or insufficiently disclosed (Thomas et al., 2026). Avatar expressiveness has been found to increase engagement only when voice, rendering, and behavior are consistent (Parmar et al., 2022; Zhang & Wu, 2024). Second, *personification* has been theorized to shape trust through perceived humanness (Shin, 2021). Named, relatable personas may build closeness (Ford & Hutchinson, 2019), but over-humanization risks creepiness once audiences realize that they are talking to a machine (Canavilhas et al., 2025). At the same time, audiences trust specific, named journalists considerably more than the news media as abstract institutions (Daniller et al., 2017), so, under a norm of human accountability, tying an agent to a real journalist should matter more than a humanlike appearance.

Third, *journalistic scope* refers to the domain of competence of an agent, that is, which types of questions and conversations an agent is allowed to engage in. Agents are more accepted for bounded, factual tasks than for interpretive ones, and users expect subjective questions to be routed to humans (Hoque et al., 2024; Hu, 2025). Fourth, *personalization*, that is, the customization of responses to individual users, is a core lever for audience reach (Ford & Hutchinson, 2019; Zhang et al., 2021) but raises questions of agency and trust (Monzer et al., 2020), may affect news reception differently (Makhortykh & Vziatysheva, 2025), and is not uniformly rewarded, as audiences often prefer low-effort interaction to deep tailoring (Zagorulko et al., 2025). Because both features signal capability or convenience, utility may override norms (Qin et al., 2025), so we derive no norm-based expectation for them.

Fifth, *journalistic role* concerns the set of journalistic principles and values an agent is trained to enact (Hanitzsch & Vos, 2018). We operationalize the neutral informer (disseminator), mood manager, and connector roles, which are deliberate choices with distinct credibility implications for human journalists (Baftiu & Dodds, 2023; Flanagin & Metzger, 2000; Mellado & Alfaro, 2020) but remain untested for AI agents. Finally, a professional-yet-personal *conversational tone* may build trust better than more formal communication (Ford & Hutchinson, 2019; Zhang et al., 2021), although warmth can undermine perceived authority (Baftiu & Dodds, 2023). Because users are becoming increasingly wary of sycophantic AI interfaces (Cheng et al., 2026), we also explored whether a witty or snarky register helps or harms trust. A norm of informing implies that entertaining roles and witty, snarky registers will be chosen less often and judged less credible than neutral, explanatory ones. We ask:

RQ1: How do variations in (a) modality, (b) personification, (c) journalistic scope, (d) personalization, (e) journalistic role, and (f) conversational tone affect audience evaluations of digital journalistic agents, measured through choice between competing agent profiles and perceived credibility?

Our pre-registered directional expectation follows interaction transfer. Richer social cues in audiovisual agents, such as a face, a voice, and a visible presence, should heighten social presence and parasocial responding (Horton & Wohl, 1956; Reeves & Nass, 1996) and thereby engagement with the agent (Chen, 2021; Li et al., 2023). Parasocial bonds also form with identifiable media figures (Horton & Wohl, 1956), and a persona modeled on a real journalist adds such a figure. Although the literature gives reasons to doubt this expectation, notably the lower acceptance of audiovisual anchors for news (Hu, 2025), we pre-registered a hypothesis concerning the boosting effect of embodied digital journalistic personas. It was tested through two contrasts, which we report separately:

H1a: Users prefer to engage with audiovisual digital journalistic personas over text-based agents.

H1b: Users prefer to engage with an AI persona of a real journalist over an anonymous AI entity.

H1b has two theoretical parents, parasocial responding to identifiable figures and a norm of human accountability. Only the comparison with a fictional named agent separates them: a name and persona without a real person behind them should help under interaction transfer but not under normative transfer.

Finally**,** responses to embodied and personalized agents are unlikely to be uniform. Individuals with favorable general attitudes toward AI may welcome humanlike and tailored agents, whereas AI-averse audiences may resist them (Qin et al., 2025). Trust in news media may shape the willingness to engage with a news organization’s agent at all (Morosoli et al., 2025), and sensitivity to anthropomorphic cues may determine whether humanlike features raise trust or provoke discomfort (Chen, 2021; Uysal et al., 2022). We therefore ask:

> RQ2: Do individual differences in general AI trust, media or news trust, and anthropomorphism moderate preferences for more versus less embodied, personified, or personalized agents?

# Methods

## Design and Procedure

We conducted an online survey experiment in the United States, the United Kingdom, and Switzerland, programmed in oTree (Chen et al., 2016). After consent, an eligibility screen (age 18 or older; residence in the target country), and a first attention check, respondents completed Task I (conjoint), a second attention check, Task II (vignette), and post-treatment measures. Median completion times were 16.3, 12.9, and 13.0 minutes in the US, UK, and Swiss samples, respectively. The instrument was administered in English (US, UK) and German (Switzerland). The study was pre-registered for the US and Swiss samples and approved by the institutional review board of [BLINDED];[1] the UK sample was added afterwards using the identical instrument. Data were collected in August 2026 (US, UK) and September 2026 (Switzerland).

[1] https://osf.io/ad64h/overview?view_only=e018c9ce624a4becb1706f284ce90e99

## Samples

US and UK respondents were recruited through CloudResearch Connect while Swiss respondents were sampled through an online panel provided by market research company Kantar. Following the pre-registration, we excluded respondents who failed the first attention check (selecting a specified color), did not complete the experimental tasks, completed the survey in less than one third of the country median (speeders), or gave identical responses across all three item batteries of Task II (straightliners). Table 2 shows the resulting analytic samples of 1,274 (US), 1,051 (UK), and 1,737 (Switzerland) respondents. The pre-registered power analysis indicated 97% power for conjoint effects of 5 percentage points and 89% power for a standardized vignette effect of $d = 0.20$ (Online Appendix, Table A12).

## Task I: Conjoint Experiment

Respondents were told that a local news outlet was planning to launch a “digital news agent” and saw five pairs of agent profiles side by side. For each pair, they chose the agent they would rather use (choice) and rated the credibility of each profile on a 0–10 slider (credibility). Profiles varied on six attributes with three levels each (Table 1). Levels were drawn independently and with equal probability for each profile (profiles were redrawn if identical), and the order of attribute rows was randomized in each round. The analytic samples yielded 12,740 (US), 10,510 (UK), and 17,370 (Switzerland) profile-level observations, with realized level shares between 31.9% and 34.5%.

**Table 2**
*Sample Flow and Composition by Country*

| | United States | United Kingdom | Switzerland |
|---|---|---|---|
| *Panel A. Sample flow (respondents)* | | | |
| Passed screening (consent, age, residence, attention check 1) | 1,373 | 1,091 | 2,530 |
| Completed the experimental tasks | 1,296 | 1,060 | 1,976 |
| Excluded: speeders (< 1/3 of median duration) | 8 | 1 | 129 |
| Excluded: straightliners (all three batteries) | 14 | 8 | 110 |
| Analytic sample | 1,274 | 1,051 | 1,737 |
| Conjoint profile observations | 12,740 | 10,510 | 17,370 |
| *Panel B. Analytic sample characteristics* | | | |
| Age, M (SD) | 40.0 (12.7) | 37.1 (12.2) | 44.2 (15.4) |
| Women, % | 53.1 | 47.7 | 46.5 |
| Bachelor's degree or higher, % | 56.7 | 61.8 | 34.9 |
| Median completion time, minutes | 16.3 | 12.9 | 13.0 |
| Failed attention check 2 (bogus attribute rated), % | 48.7 | 49.9 | 74.3 |

## Task II: Vignette Experiment

Respondents first indicated which of two formats they would rather use, a text-based chatbot or an audiovisual persona, each described as modeled on a real journalist (Q1, baseline preference), and were then randomly assigned to see a demonstration screenshot of one of the two formats (see Figure 1). The primary outcome was willingness to interact with an agent of this format that is “a digital version of a journalist whose articles you enjoy” (Q2; 1–10 slider). Secondary outcomes were 1–5 ratings of the likelihood of using the agent for different purposes (Q3) and news topics (Q4) and of the importance of different journalistic values for the agent (Q10).

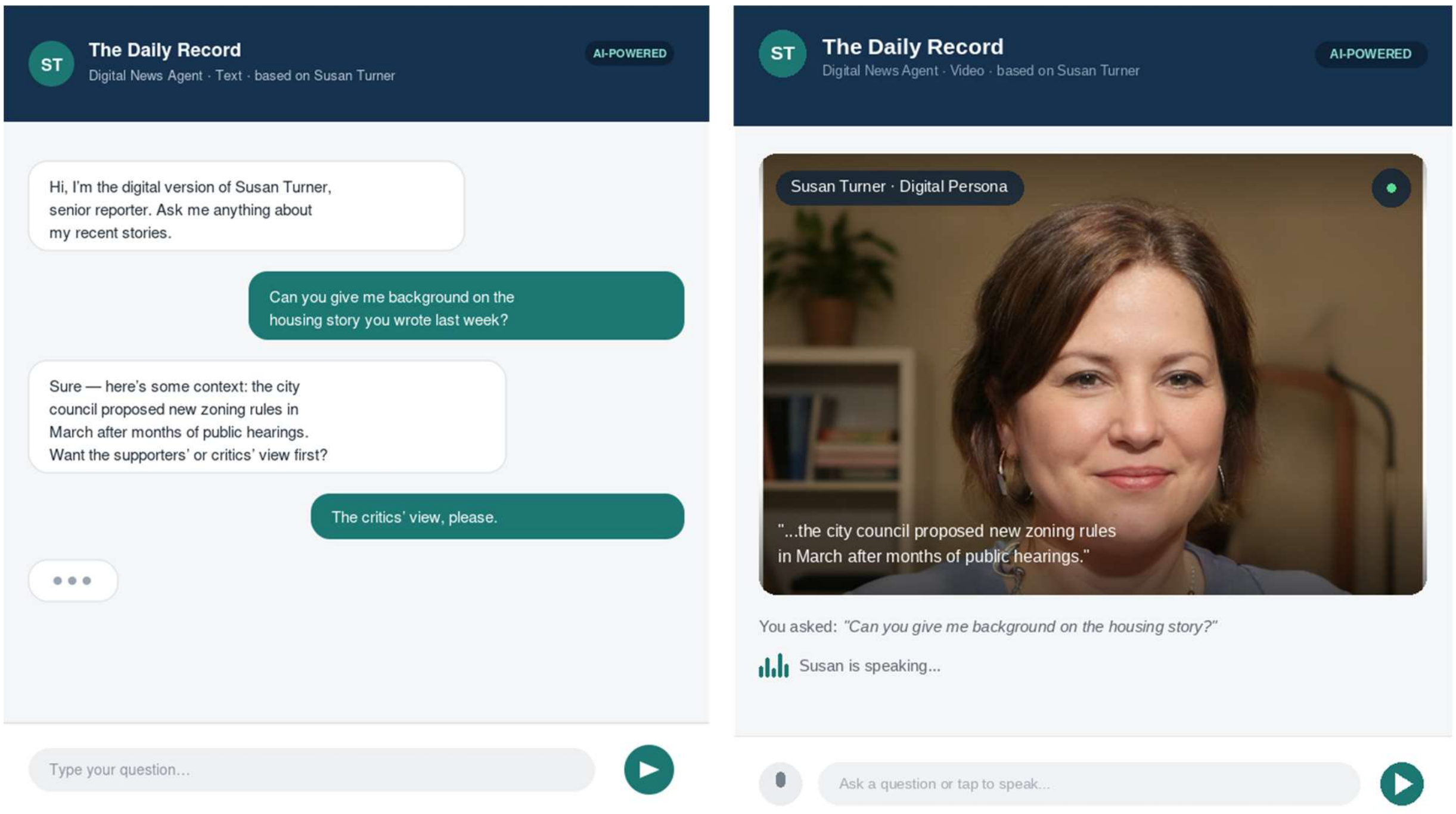

**Figure 1.** Screenshot of the digital news agent from the text-based chatbot (left panel) or audiovisual persona condition (right panel).

## Moderators and Controls

After the experimental tasks, respondents completed sociodemographic items, an 11-item anthropomorphism scale referring to the agent they had just seen (Shen et al., 2024; Cronbach’s $\alpha$ = .93–.94 across countries), an 8-item general attitudes toward AI scale (Schepman & Rodway, 2023; negative items reverse-coded to form a general AI trust score; $\alpha$ = .72–.88), and a 3-item news-media trust scale adapted from Kohring and Matthes (2007), all on 5-point agreement scales ($\alpha$ = .79–.87). All mean composite scores were *z*-standardized within country.

## Data analysis

All models were estimated separately by country. For Task I, we estimated average marginal component effects (AMCEs) with OLS linear probability models of choice and OLS models of credibility, regressing the outcome on dummies for the non-reference levels of all six attributes (Level 1 in Table 1), adjusting for gender, age, general AI trust, and media trust, and clustering standard errors by respondent (Hainmueller et al., 2014). H1a and H1b were tested with one-sided tests ($\alpha = .05$) of the coefficients for the audiovisual modality level (relative to the text-based reference level) and the real-journalist personification level (relative to the anonymous reference level); all other effects are reported with two-sided 95% confidence intervals. For Task II, Q2 was regressed on the condition (1 = audiovisual persona), controlling for Q1 baseline preference, gender, age, education, general AI trust, and media trust, with HC3 standard errors; H1a was again tested one-sided. Secondary Task II items were analyzed exploratorily with Benjamini–Hochberg (1995) corrections within item family and country. RQ2 was examined by adding interactions between the experimental factor and each standardized moderator, one moderator at a time (and jointly in Task II); these analyses are exploratory.

## Deviations From the Pre-Registration

Five points deviate from, or clarify, the pre-registration. First, the UK sample was added after registration. Second, the plan retains respondents who fail only the second, conceptual attention check (rating a bogus attribute) if they make up less than 15% of the sample. However, failure rates were far higher (49% in the US, 50% in the UK, 74% in Switzerland) because instructions for the task were unclear. For this unexpected case, we retained them in the main analyses and re-estimated all models testing H1a and H1b without them as robustness checks. Third, failing the first attention check was intended to end the survey but did not do so in real time; these respondents were excluded in the analysis. Fourth, we checked the left–right position of profiles, which revealed a tendency to choose the left-hand profile in the Swiss sample; we added a position covariate as a sensitivity analysis. Fifth, the pre-registered H1 was tested through two contrasts, audiovisual modality and real-journalist personification, which we now label H1a and H1b. Table A7 in the Online Appendix lists these points in detail.

# Results

## Task I: Choice Between Agent Profiles (RQ1, H1a, and H1b)

Figure 2 shows the AMCEs on choice (all estimates: Table A1). Audiovisual agents were chosen less often than text-based agents in every country (Table 3): −5.1 percentage points (pp) in the US (95% CI [−7.3, −2.8]), −8.6 pp in the UK ([−11.0, −6.1]), and −4.5 pp in Switzerland ([−6.4, −2.5]). The pre-registered one-sided tests were far from significant (all $p > .99$), so H1a was not supported; the two-sided tests were significant in the opposite direction in all countries (all $p < .001$). Audio-only agents were also disfavored relative to text (−7.4, −8.4, and −5.2 pp).

**Table 3**
*Tests of H1a and H1b: Effects of More Embodied Agent Designs on Choice, Credibility, and Engagement*

| Contrast | Country | Estimate | SE | 95% CI | One-sided p | Support |
| --- | --- | --- | --- | --- | --- | --- |
| *Panel A. Task I, choice (percentage points)* | | | | | | |
| Audiovisual vs. textual (H1a) | US | −5.1 | 1.1 | [−7.3, −2.8] | > .99 | No |
| | UK | −8.6 | 1.2 | [−11.0, −6.1] | > .99 | No |
| | CH | −4.5 | 1.0 | [−6.4, −2.5] | > .99 | No |
| Real-journalist persona vs. anonymous entity (H1b) | US | 3.6 | 1.1 | [1.5, 5.8] | < .001 | Yes |
| | UK | 9.8 | 1.2 | [7.4, 12.1] | < .001 | Yes |
| | CH | 3.7 | 0.9 | [1.8, 5.5] | < .001 | Yes |
| *Panel B. Task I, credibility (0–10 scale points)* | | | | | | |
| Audiovisual vs. textual (H1a) | US | −0.11 | 0.05 | [−0.20, −0.02] | .990 | No |
| | UK | −0.07 | 0.05 | [−0.18, 0.03] | .924 | No |
| | CH | −0.01 | 0.04 | [−0.09, 0.07] | .637 | No |
| Real-journalist persona vs. anonymous entity (H1b) | US | 0.13 | 0.05 | [0.04, 0.22] | .002 | Yes |
| | UK | −0.06 | 0.05 | [−0.17, 0.04] | .892 | No |
| | CH | 0.03 | 0.04 | [−0.05, 0.11] | .243 | No |
| *Panel C. Task II, willingness to interact (Q2; 1–10 scale points)* | | | | | | |
| Audiovisual persona vs. text chatbot (H1a) | US | −1.34 | 0.12 | [−1.58, −1.10] | > .99 | No |
| | UK | −1.53 | 0.13 | [−1.79, −1.27] | > .99 | No |
| | CH | −0.31 | 0.10 | [−0.51, −0.12] | > .99 | No |

*Note.* Task I entries are average marginal component effects and Task II entries covariate-adjusted OLS coefficients. Tests are one-sided ($\alpha = .05$), as pre-registered. CI = confidence interval (two-sided, 95%). US = United States, UK = United Kingdom, CH = Switzerland.

**Figure 2**

*Average Marginal Component Effects of Agent Design Attributes on Choice, by Country*

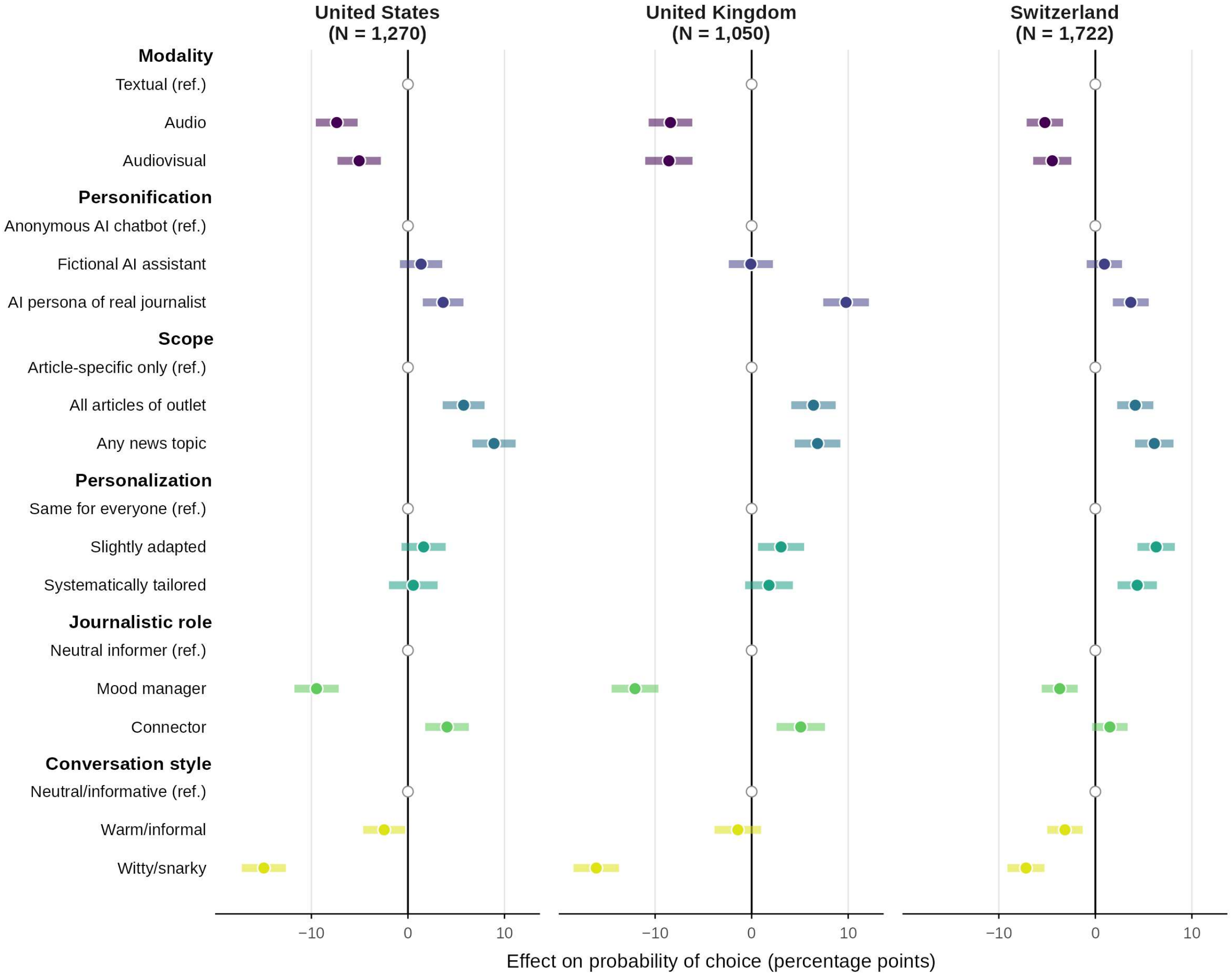

*Note.* Points show AMCEs in percentage points relative to the reference level of each attribute (hollow points, at zero); horizontal lines are 95% confidence intervals from OLS linear probability models. *N* = respondents included in the models (listwise deletion of missing scale scores).

H1b was supported on choice: an AI persona of a real journalist was chosen more often than an anonymous entity in the US (+3.6 pp, one-sided $p < .001$), the UK (+9.8 pp), and Switzerland (+3.7 pp; both $p < .001$). A fictional named agent (“Alex”) did not differ reliably from the anonymous entity (+1.4, −0.1, and +0.9 pp; all $p > .20$).

Broader scope was consistently preferred: relative to single-article scope, answering questions about all articles of the outlet increased choice by +4.1 to +6.4 pp, and answering any news question by +6.1 to +8.9 pp (all $p < .001$). Personalization effects were small and varied by country: slight adaptation raised choice by +1.6 to +6.3 pp and systematic tailoring by +0.6 to +4.3 pp, but the joint test was not significant in the US ($p = .328$) and systematic tailoring was significant only in Switzerland.

Journalistic role and tone mattered substantially. Compared with a neutral informer, a mood manager was chosen less often (−3.7 to −12.1 pp; all $p < .001$), whereas a connector was chosen more often in the US (+4.0 pp) and UK (+5.1 pp) but not significantly so in Switzerland (+1.5 pp, $p = .109$). A warm and informal tone lowered choice slightly (−1.4 to −3.2 pp; significant in the US and Switzerland), and a witty and snarky tone lowered it strongly (−7.2 to −16.1 pp; all $p < .001$). Pooled models indicated country differences for every attribute except scope (all $p \leq .049$).

Credibility ratings were less sensitive to design than choice (Table A2). Audiovisual modality had small negative or null effects (−0.11, −0.07, and −0.01 scale points; Table 3). The real-journalist persona raised credibility only in the US (+0.13, one-sided $p = .002$), so H1b was supported for credibility in one of three countries. The clearest credibility penalties came from entertaining roles and tones: mood manager (−0.12 to −0.63) and witty and snarky tone (−0.21 to $-0.72$). Systematic tailoring lowered credibility in the US ($-0.25$) and UK ($-0.44$, both $p < .001$) but not in Switzerland ($+0.08$, $p = .055$).

## Task II: Chatbot Versus Audiovisual Persona (H1a)

At baseline (Q1), a majority preferred the text-based chatbot in the US (59%) and UK (63%), and a plurality in Switzerland (47%), compared with 23%, 19%, and 26% for the audiovisual persona. Willingness to interact (Q2) was lower in the persona condition in all three countries (Figure 3): $M = 4.94$ versus 6.38 in the US, 4.76 versus 6.31 in the UK, and 5.70 versus 6.06 in Switzerland. The adjusted persona effects (Table 3) were $b = -1.34$, $-1.53$, and $-0.31$, corresponding to unadjusted standardized differences of $d = -0.54$, $-0.62$, and $-0.15$. H1a was therefore not supported in any country (one-sided $p > .99$); two-sided tests indicated significantly lower engagement with the persona in all countries ($p \leq .001$). Exploratory secondary outcomes are reported in Table A3.

In sum, H1a was not supported on any outcome in any country (choice, credibility, and engagement), whereas H1b was supported for choice in all three countries and for credibility in the US only.

**Figure 3**
*Willingness to Interact With a Text-Based Chatbot Versus an Audiovisual Persona (Task II, Q2)*

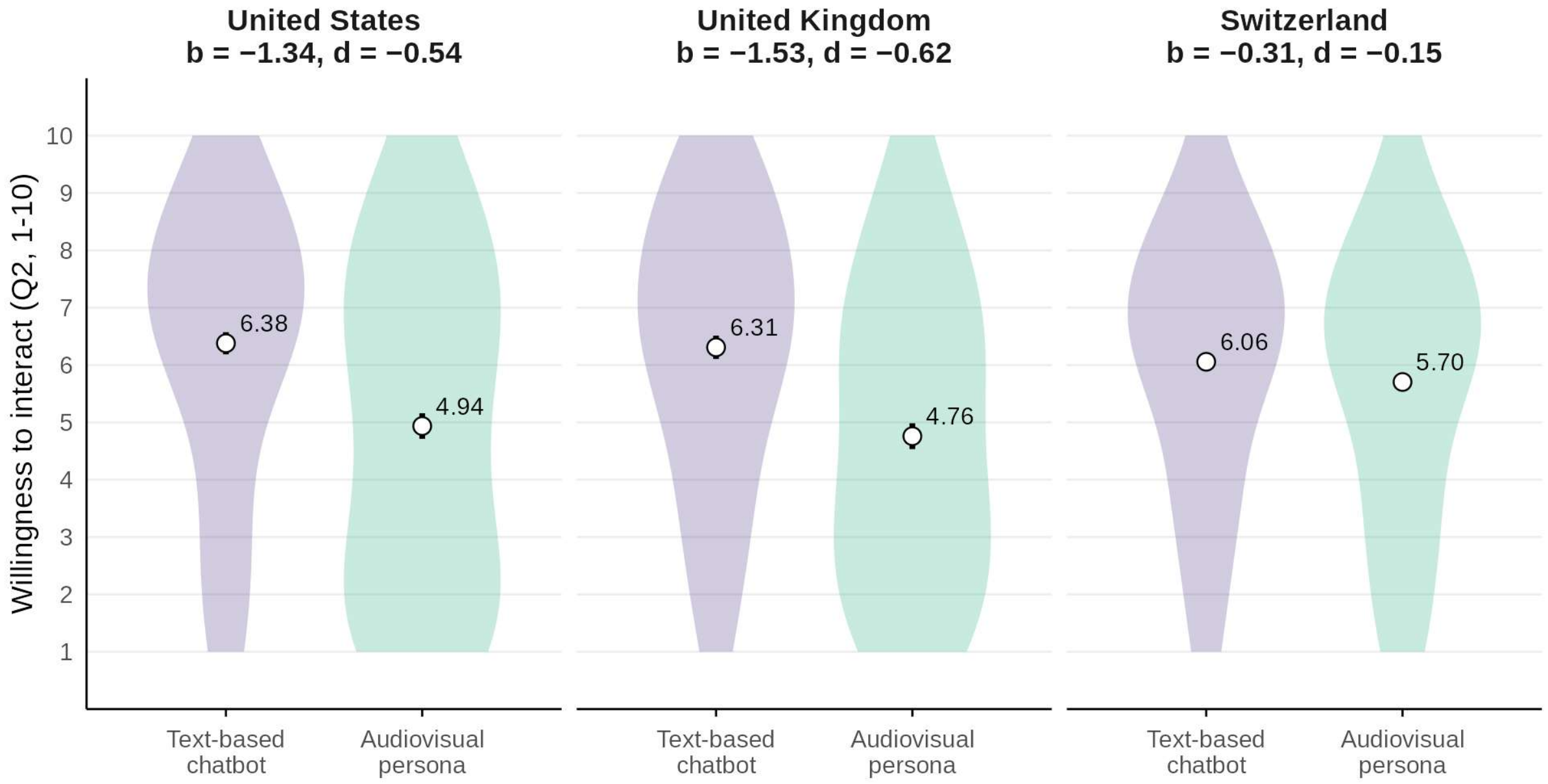

*Note.* Violins show the distribution of Q2 (1–10); points and bars show means with 95% confidence intervals. $b$ = covariate-adjusted persona effect; $d$ = unadjusted standardized mean difference.

## Individual Differences (RQ2)

In Task II, moderation was largely confined to the US (Table A4). There, the persona penalty was smaller among respondents with higher media trust (interaction $b = +0.41$ scale points per SD, $p < .001$) and higher anthropomorphism scores (+0.37, $p = .002$), whereas the corresponding interactions were near zero in the UK (+0.04 and +0.08) and Switzerland (+0.02 and +0.02). General AI trust did not moderate the persona effect in the US or UK; in Switzerland, higher AI trust predicted a larger persona penalty in the joint (−0.27, $p = .010$) but not the single-moderator model (−0.17, $p = .092$).

In Task I, 26 of 108 attribute-level × moderator interaction tests had $p < .05$ (US 10, UK 11, Switzerland 5), compared with about 5.4 expected by chance, and 19 of these involved personalization (Table A5). Respondents with higher AI trust and higher anthropomorphism scores responded more favorably to systematically tailored agents (AI trust × systematic tailoring: +6.8 pp per SD in the US and +4.5 pp in the UK, but +0.4 pp in Switzerland). Interactions involving H1a or H1b were isolated: the audiovisual penalty was smaller at higher anthropomorphism in Switzerland (+3.4 pp per SD, $p = .001$), and the real-journalist advantage was larger at higher anthropomorphism in the UK (+3.3 pp, $p = .008$) and at higher media trust in Switzerland (+2.8 pp, $p = .004$).

## Robustness

The Task I estimates were essentially unchanged when running the models without controls, with non-clustered standard errors, or with a profile-position covariate (Table A6). Alternative logit models agreed with the linear probability models in sign and significance for all 36 hypothesized coefficients. Excluding all respondents who failed the second attention check reduced the samples to 653 (US), 526 (UK), and 444 (Switzerland) respondents and widened confidence intervals but did not alter the audiovisual or Task II results; the real-journalist advantage in Switzerland became smaller and nonsignificant (+2.5 pp, one-sided $p = .093$).

# Discussion

Our findings complicate a common intuition in the debate on digital journalistic agents, namely that richer and more humanlike interfaces will bring audiences closer to news organizations. Audiences in all three countries chose text over audio and video, favored an agent tied to a real journalist but not one that was simply given a human name, and penalized entertaining roles and witty registers on both choice and credibility. This pattern is more consistent with normative transfer than with interaction transfer based on humanlike cues, although the modality results alone do not separate normative transfer from usability accounts.

H1a was not supported. Audiovisual agents were chosen 4.5 to 8.6 percentage points less often than text-based agents, drew less willingness to interact than a chatbot, and baseline preference favored the chatbot in all three countries. The social-presence strand of interaction transfer (Horton & Wohl, 1956; Reeves & Nass, 1996) predicted the opposite. Four non-exclusive explanations deserve attention.

First, text may fit the task better, which relates to the usability strand of interaction transfer. The agents were presented as a way to ask questions about the news, a task for which text is scannable, self-paced, private, and cheap, whereas voice or video require the ability to listen, attention, and some social exposure. Users prefer text for complex, important, or sensitive tasks and in public settings (Riefle & Benz, 2024), although speech outperformed text on efficiency and enjoyment in a laboratory setting regarding information-seeking tasks (Rzepka et al., 2022). A penalty arising from task misfit could predict the modality results without any relationship to journalism’s norms, so these results cannot separate the two logics.

Second, audiovisual agents make claims about authenticity that text does not. A synthetic face and voice invite comparison with a human journalist and, for some audiences, with deepfakes, which journalists themselves view with concern (Panagopoulos, 2025; Raemy & Puppis, 2025). Strong human likeness can provoke discomfort or identity threat (Tao et al., 2025; Uysal et al., 2022), further decreasing the appeal of the audiovisual modality.

Third, the penalty concerned preference rather than credibility. Modality moved choice and engagement but had small or null effects on credibility, so respondents did not judge audiovisual agents to be less credible; they simply did not want to use them (credibility was, however, less sensitive to design than choice, so null effects are weak evidence). This decoupling fits the view that engagement is multidimensional (Steensen et al., 2020) and cautions against treating strategies that raise liking as strategies that build credibility.

Fourth, novelty may play a role. Compared to text chatbots, which increasingly become part of information-seeking heuristics (Vziatysheva, 2026), audiovisual personas remain unfamiliar. Because aversion to algorithms can fade with experience (Leffrang et al., 2023), the audiovisual modality penalty is best read as a snapshot of early encounters rather than a stable preference.

H1b was supported for choice in all three countries. An AI persona of a real journalist was chosen more often than an anonymous AI entity (+3.6 to +9.8 percentage points), whereas a fictional named agent did not differ from the anonymous entity. This contrast holds the agent’s function constant while varying the accountability cue, which makes it the clearest test between the two logics: a name and a persona alone did not earn the benefit of humanization; audiences rewarded an agent anchored in a real, identifiable journalist. This is consistent with research showing that trust attaches to concrete, named sources rather than to the news media as abstract institutions (Daniller et al., 2017).

Human anchoring and human appearance thus may be regarded as separable levers: in Task II, both formats were modeled on a real journalist, yet the audiovisual version was still evaluated less favorably. We interpret the real-journalist effect cautiously: the conjoint experiment cannot separate the identity cue from the expertise or editorial quality that a named journalist may signal, and the credibility effect was reliable only in the US.

The strongest penalties concerned role and tone, where normative transfer makes its clearest prediction. A mood manager role reduced choice by 3.7 to 12.1 percentage points and a witty, snarky register by 7.2 to 16.1 percentage points, and both also lowered credibility, whereas a connector role was mildly favored in the US and UK. Audiences appear to expect an agent that speaks for a news organization to inform and explain rather than to entertain or manage moods (Hanitzsch & Vos, 2018).

Scope and personalization mark the limits of normative transfer. Broader scope, particularly answering any news-related question, was among the most consistently favored features (+4.1 to +8.9 percentage points) and was not penalized in terms of credibility, which fits the finding that audiences appreciate AI they perceive as more capable (Qin et al., 2025); utility apparently outweighed accountability norms, as in the conditional positive violations that Thomas et al. (2026) describe. Yet an agent that answers beyond the outlet’s own reporting is more likely to err and harder to hold accountable (EBU, 2025b), so scope is an editorial decision about authority and accountability (Diakopoulos, 2019; Lewis et al., 2019) that should not be left to user preferences alone.

Personalization was polarizing rather than uniformly beneficial. Its effects on choice were small and varied by country, systematic tailoring lowered credibility in the US and UK, and respondents with higher AI trust and anthropomorphism scores responded more favorably to tailored agents in exploratory analyses, consistent with accounts that stress the conditions under which personalization is appreciated or resisted (Monzer et al., 2020; Qin et al., 2025). Tailoring should therefore be optional and transparent rather than a default, not least because it may conflict with exposure diversity (Bastian et al., 2021).

Individual differences explained little. The audiovisual penalty had inconsistent relationship with predictors: general AI trust did not meaningfully moderate it outside Switzerland, and media trust and anthropomorphism moderated it only in the US. Because anthropomorphism was measured after exposure, these associations may reflect liking as much as predisposition.

These results refine how expectations regarding audience-facing AI applications travel to the journalism domains. Interaction transfer treats journalism as one more context for general principles of human–technology interaction; normative transfer treats the AI agent as one more object of journalism’s expectations. Our data are more consistent with the second reading, but not uniformly. Modality, scope, and personalization effects are compatible with usability accounts. The real-journalist advantage without a benefit of a fictional name, and penalties for entertaining roles and tones that moved credibility as well as choice, are harder to reconcile with humanlike cues or task fit alone, although an entertaining agent also fits an information task poorly. Humanlike cues did not automatically raise engagement, and audiences appear to read them through journalism’s norms, rewarding human anchoring rather than human likeness. Two implications follow. First, engagement and credibility should be treated as separate outcomes in research on news agents, because features that move one need not move the other. Second, normative transfer is boundary-conditioned: clearest for role, tone, and anchoring and weakest where capability was at stake, which suggests that audiences trade norms against utility.

For newsrooms experimenting with audience-facing applications, three design principles follow. First, text-based interaction is a defensible default, and embodiment is an option whose configuration, for instance realistic voice and visual behavior, is yet to be explored. Second, if an agent is anchored in a journalist, the link should be visible and accountable, because the connection to a named human, rather than a humanlike appearance, is what audiences appear to reward. Third, for outlets with a classic news profile like the local outlet in our scenario, neutral and explanatory registers are the safest choice, whereas entertainment-oriented roles, snark behavior, and content personalization appear as credibility risks. However, preferences are not equal to reliance (Lee & See, 2004), so they need to be complemented by research on accuracy and calibrated trust.

An observed preference towards real-journalist persona also raises ethical questions. An agent that speaks in a real journalist’s name duplicates part of that person’s professional identity, which calls for consent, transparency, and harm mitigation (Danaher & Nyholm, 2025). If audiences reward the link to a named journalist but not the imitation of face and voice, text-based agents attributed to a consenting journalist may capture much of the benefit with fewer ethical risks.

Several limitations qualify these conclusions. First, we measured stated preferences in response to descriptions and static screenshots of hypothetical agents. “Audiovisual” was conveyed in the conjoint task as “like a video call”, which leaves quality and realism to the imagination, and each vignette condition showed a single screenshot of one persona, so the effect may partly reflect this persona. Second, the modality manipulation bundles voice, face, human likeness, and interaction format; that audio-only agents were also disfavored suggests that part of the effect is not about the visual channel. Third, AMCEs describe average effects on choice, not majority preferences (Abramson et al., 2022), exposure was a single, brief encounter, and engagement was operationalized as willingness to interact. Fourth, normative transfer is inferred from attribute effects rather than measured directly, so the modality results in particular cannot separate it from usability accounts. Fifth, the scenario described a local news outlet without naming a brand or outlet type; penalties for entertaining roles and tones may be smaller for outlets whose audiences expect a more informal or entertaining register.

Future research can address these limitations. Experiments with functioning prototypes could vary voice, motion, and the degree of (visual) realism independently, use several personas, and test whether behavioral congruence turns the embodiment penalty into a benefit. Comparing text-based agents with and without attribution to a named journalist, and with varied disclosure designs (Toff & Simon, 2024), would isolate human anchoring from human likeness, and direct tests of normative transfer should manipulate accountability cues and measure audiences’ norm expectations to separate them from utilitarian explanations. Longitudinal and field designs with behavioral outcomes would show whether stated preferences translate into engagement and whether reservations fade with experience (Leffrang et al., 2023).

In conclusion, digital journalistic agents are being built faster than their design has been studied. Across three countries, audiences did not reward the richer, more humanlike interfaces that social-presence theories predict; they favored agents anchored in a real journalist and penalized entertaining roles and witty registers. We interpret this pattern as more consistent with normative transfer than with interaction transfer: audiences appear to apply to AI interlocutors the expectations they hold toward journalism, rather than simply applying general interaction principles to news, so that human anchoring matters more than human likeness. Newsrooms can therefore consider designing agents as text-first, accountable, informative public-facing instruments, and research should test these norms directly.

# References

Abramson, S. F., Koçak, K., & Magazinnik, A. (2022). What do we learn about voter preferences from conjoint experiments? *American Journal of Political Science*. https://doi.org/10.1111/ajps.12714

Akrich, M. (1992). The de-scription of technical objects. In W. E. Bijker & J. Law (Eds.), *Shaping technology/building society: Studies in sociotechnical change* (pp. 205–224). MIT Press.

Baftiu, D., & Dodds, T. (2023). Adapting to Twitter: The entanglement of journalistic values and online personas. *Journalism Studies, 24*(11), 1295–1315. https://doi.org/10.1080/1461670X.2023.2209812

Bastian, M., Helberger, N., & Makhortykh, M. (2021). Safeguarding the journalistic DNA: Attitudes towards the role of professional values in algorithmic news recommender designs. *Digital Journalism, 9*(6), 835–863. https://doi.org/10.1080/21670811.2021.1912622

Bastian, M., Trilling, D., & Makhortykh, M. (2026). Incorporation of journalistic approaches into algorithm design. In A. Sarısakaloglu & M. Löffelholz (Eds.), *The handbook of artificial intelligence and journalism* (pp. 193–205). Wiley.

Benjamini, Y., & Hochberg, Y. (1995). Controlling the false discovery rate: A practical and powerful approach to multiple testing. *Journal of the Royal Statistical Society: Series B (Methodological), 57*(1), 289–300. https://doi.org/10.1111/j.2517-6161.1995.tb02031.x

Canavilhas, J., Gonçalves, A., Biolchi, B., & Occhipinti, G. (2025). Notícias apresentadas por IA: A ascensão dos pivôs artificiais no jornalismo mundial. *Revista de la Asociación Española de Investigación de la Comunicación*. https://doi.org/10.24137/raeic.12.e.2

Chen, Q. (2021). How anthropomorphism affects trust in intelligent personal assistants. *Industrial Management & Data Systems, 121*, 2722–2737. https://doi.org/10.1108/IMDS-12-2020-0761

Chen, D. L., Schonger, M., & Wickens, C. (2016). oTree—An open-source platform for laboratory, online, and field experiments. *Journal of Behavioral and Experimental Finance, 9*, 88–97. https://doi.org/10.1016/j.jbef.2015.12.001

Cheng, M., Lee, C., Khadpe, P., Yu, S., Han, D., & Jurafsky, D. (2026). Sycophantic AI decreases prosocial intentions and promotes dependence. *Science, 391*(6792), Article eaec8352. https://doi.org/10.1126/science.aec8352

Choi, M., & Jang, J. (2026). AI in the newsroom: How presentation of AI anchor and viewers’ familiarity with AI shape perceptions of AI anchor. *Mass Communication and Society*. https://doi.org/10.1080/15205436.2025.2607505

Cools, H., & Diakopoulos, N. (2024). Uses of generative AI in the newsroom: Mapping journalists’ perceptions of perils and possibilities. *Journalism Practice, 20*(3), 878–896. https://doi.org/10.1080/17512786.2024.2394558

Danaher, J., & Nyholm, S. (2025). The ethics of personalised digital duplicates: A minimally viable permissibility principle. *AI and Ethics, 5*(2), 1703–1718. https://doi.org/10.1007/s43681-024-00513-7

Daniller, A. M., Allen, D., Tallevi, A., & Mutz, D. C. (2017). Measuring trust in the press in a changing media environment. *Communication Methods and Measures, 11*(1), 76–85. https://doi.org/10.1080/19312458.2016.1271113

De-Lima-Santos, M.-F., & Ceron, W. (2022). Artificial intelligence in news media: Current perceptions and future outlook. *Journalism and Media, 3*(1), 13–26. https://doi.org/10.3390/journalmedia3010002

Diakopoulos, N. (2019). *Automating the news: How algorithms are rewriting the media*. Harvard University Press.

European Broadcasting Union. (2025a). *KI-Kjetil: TV 2’s AI avatar that transformed election coverage*. https://tech.ebu.ch/news/2025/10/ki-kjetil-tv-2-s-ai-avatar-that-transformed-election-coverage

European Broadcasting Union. (2025b). *News report 2025: Leading newsrooms in the age of generative AI*. https://www.ebu.ch/about/public-service-media

Flanagin, A. J., & Metzger, M. J. (2000). Perceptions of Internet information credibility. *Journalism & Mass Communication Quarterly, 77*(3), 515–540. https://doi.org/10.1177/107769900007700304

Fletcher, R., Andı, S., Badrinathan, S., Eddy, K. A., Kalogeropoulos, A., Mont’Alverne, C., Robertson, C. T., Arguedas, A. R. A., Schulz, A., Toff, B., & Nielsen, R. K. (2024). The link between changing news use and trust: Longitudinal analysis of 46 countries. *Journal of Communication*. https://doi.org/10.1093/joc/jqae044

Ford, H., & Hutchinson, J. (2019). Newsbots that mediate journalist and audience relationships. *Digital Journalism, 7*(8), 1013–1031. https://doi.org/10.1080/21670811.2019.1626752

Gambino, A., Fox, J., & Ratan, R. (2020). Building a stronger CASA: Extending the computers are social actors paradigm. *Human-Machine Communication, 1*, 71–86. https://doi.org/10.30658/hmc.1.5

Gutiérrez-Caneda, B., Vázquez-Herrero, J., & López-García, X. (2023). AI application in journalism: ChatGPT and the uses and risks of an emergent technology. *El Profesional de la Información*. https://doi.org/10.3145/epi.2023.sep.14

Hainmueller, J., Hopkins, D. J., & Yamamoto, T. (2014). Causal inference in conjoint analysis: Understanding multidimensional choice via stated preference experiments. *Political Analysis, 22*(1), 1–30. https://doi.org/10.1093/pan/mpt024

Hanitzsch, T., & Vos, T. P. (2018). Journalism beyond democracy: A new look into journalistic roles in political and everyday life. *Journalism, 19*(2), 146–164. https://doi.org/10.1177/1464884916673386

Heyselaar, E. (2023). The CASA theory no longer applies to desktop computers. *Scientific Reports, 13*. https://doi.org/10.1038/s41598-023-46527-9

Hoque, M. N., Mahfuz, A. A., Kindi, M., & Hassan, N. (2024). Towards designing a question-answering chatbot for online news: Understanding questions and perspectives. In *Proceedings of the 2024 CHI Conference on Human Factors in Computing Systems*. ACM. https://doi.org/10.1145/3613904.3642007

Horton, D., & Wohl, R. (1956). Mass communication and para-social interaction: Observations on intimacy at a distance. *Psychiatry, 19*(3), 215–229. https://doi.org/10.1080/00332747.1956.11023049

Hu, M. (2025). Research on the application of generative AI-based virtual anchors in news reporting. *Communications in Humanities Research*. https://doi.org/10.54254/2753-7064/2025.km27818

Jones, B., & Jones, R. (2019). Public service chatbots: Automating conversation with BBC News. *Digital Journalism, 7*(8), 1032–1053. https://doi.org/10.1080/21670811.2019.1609371

Kim, H. M., Lee, E.-J., Park, J. W., & Walter, N. (2026). Synthetic news, natural doubts? A meta-analysis of credibility perceptions of AI-generated news. *Cyberpsychology, Behavior, and Social Networking, 29*, 281–288. https://doi.org/10.1177/21522715261439452

Kim, J., Xu, K., & Merrill, K. (2022). Man vs. machine: Human responses to an AI newscaster and the role of social presence. *The Social Science Journal*. https://doi.org/10.1080/03623319.2022.2027163

Kohring, M., & Matthes, J. (2007). Trust in news media: Development and validation of a multidimensional scale. *Communication Research, 34*(2), 231–252. https://doi.org/10.1177/0093650206298071

Lee, J. D., & See, K. A. (2004). Trust in automation: Designing for appropriate reliance. *Human Factors, 46*(1), 50–80. https://doi.org/10.1518/hfes.46.1.50_30392

Leffrang, D., Bösch, K., & Müller, O. (2023). Do people recover from algorithm aversion? An experimental study of algorithm aversion over time. In *Proceedings of the 56th Hawaii International Conference on System Sciences* (pp. 4016–4025). https://doi.org/10.24251/HICSS.2023.491

Lewis, S. C., Guzman, A. L., & Schmidt, T. R. (2019). Automation, journalism, and human–machine communication: Rethinking roles and relationships of humans and machines in news. *Digital Journalism, 7*(4), 409–427. https://doi.org/10.1080/21670811.2019.1577147

Li, Q., Luximon, Y., & Zhang, J. (2023). The influence of anthropomorphic cues on patients’ perceived anthropomorphism, social presence, trust building, and acceptance of health care conversational agents: Within-subject web-based experiment. *Journal of Medical Internet Research, 25*, Article e44479. https://doi.org/10.2196/44479

Lokot, T., & Diakopoulos, N. (2016). News bots: Automating news and information dissemination on Twitter. *Digital Journalism, 4*(6), 682–699. https://doi.org/10.1080/21670811.2015.1081822

Makhortykh, M., & Vziatysheva, V. (2025). Impact of personalization algorithms on news reception. In A. Sarısakaloglu & M. Löffelholz (Eds.), *The handbook of artificial intelligence and journalism* (pp. 311–325). Wiley.

Mellado, C., & Alfaro, A. (2020). Platforms, journalists and their digital selves. *Digital Journalism, 8*(10), 1258–1279. https://doi.org/10.1080/21670811.2020.1817763

Monzer, C., Moeller, J., Helberger, N., & Eskens, S. (2020). User perspectives on the news personalisation process: Agency, trust and utility as building blocks. *Digital Journalism, 8*(9), 1142–1162. https://doi.org/10.1080/21670811.2020.1773291

Morosoli, S., Reséndez, V., Naudts, L., Helberger, N., & de Vreese, C. (2025). “I resist”: A study of individual attitudes towards generative AI in journalism and acts of resistance, risk perceptions, trust and credibility. *Digital Journalism*. https://doi.org/10.1080/21670811.2024.2435579

Niu, Y., Zainudin, S. N. F. S., & Kamarudin, S. (2026). AI anchors from a uses and gratifications perspective: An exploratory study of past, present, and future trends. *Online Journal of Communication and Media Technologies*. https://doi.org/10.30935/ojcmt/18478

Panagopoulos, A. M. (2025). The double-edged sword of deepfakes in journalism and user-generated content. *PromptAI Academy Journal*. https://doi.org/10.37497/promptai.4.2025.87

Parmar, D., Ólafsson, S., Utami, D., Murali, P., & Bickmore, T. (2022). Designing empathic virtual agents. *Autonomous Agents and Multi-Agent Systems, 36*. https://doi.org/10.1007/s10458-021-09539-1

Pérez Altable, L., & Díaz-Noci, J. (2023). Exploring news avoidance in the Spanish hybrid media landscape. *Revista Dígitos*. https://doi.org/10.7203/drdcd.v0i9.273

Pignard-Cheynel, N., & Amigo, L. (2023). (Re)connecting with audiences: An overview of audience-inclusion initiatives in European French-speaking local news media. *Journalism, 24*(12), 2612–2631. https://doi.org/10.1177/14648849231173299

Qin, X., Zhou, X., Chen, C., Wu, D., Zhou, H., Dong, X., Cao, L., & Lu, J. G. (2025). AI aversion or appreciation? A capability–personalization framework and a meta-analytic review. *Psychological Bulletin, 151*(5), 580–599. https://doi.org/10.1037/bul0000477

Raemy, P., & Puppis, M. (2025). The impacts of deepfakes on journalism: Risks, opportunities, and changes in news organizations. *Communications*. https://doi.org/10.1515/commun-2024-0211

Reeves, B., & Nass, C. (1996). *The media equation: How people treat computers, television, and new media like real people and places*. CSLI Publications; Cambridge University Press.

Riedl, A., & Eberl, J.-M. (2022). Audience expectations of journalism: What’s politics got to do with it? *Journalism, 23*(8), 1682–1699. https://doi.org/10.1177/1464884920976422

Riefle, L., & Benz, C. (2024). User preferences for interaction modalities: The influence of task, context, and user characteristics when interacting with conversational agents. In *Proceedings of the 57th Hawaii International Conference on System Sciences*. https://doi.org/10.24251/hicss.2024.481

Rzepka, C., Berger, B., & Hess, T. (2022). Voice assistant vs. chatbot: Examining the fit between conversational agents’ interaction modalities and information search tasks. *Information Systems Frontiers, 24*(3), 839–856. https://doi.org/10.1007/s10796-021-10226-5

Schepman, A., & Rodway, P. (2023). The general attitudes towards artificial intelligence scale (GAAIS): Confirmatory validation and associations with personality, corporate distrust, and general trust. *International Journal of Human–Computer Interaction, 39*(13), 2724–2741. https://doi.org/10.1080/10447318.2022.2085400

Shen, P., Zhang, F., Fan, X., & Liu, F. (2024). Artificial intelligence psychological anthropomorphism: Scale development and validation. *The Service Industries Journal, 44*(15–16), 1061–1092. https://doi.org/10.1080/02642069.2024.2366970

Shin, D. (2021). The perception of humanness in conversational journalism: An algorithmic information-processing perspective. *New Media & Society, 24*, 2680–2704. https://doi.org/10.1177/1461444821993801

Skovsgaard, M., & Andersen, K. (2020). Conceptualizing news avoidance: Towards a shared understanding of different causes and potential solutions. *Journalism Studies, 21*, 459–476. https://doi.org/10.1080/1461670X.2019.1686410

Steensen, S., Ferrer-Conill, R., & Peters, C. (2020). (Against a) theory of audience engagement with news. *Journalism Studies, 21*, 1662–1680. https://doi.org/10.1080/1461670X.2020.1788414

Tao, Z., Liu, Y., Qiu, J., & Li, S. (2025). Impact of virtual avatar appearance realism on perceptual interaction experience: A network meta-analysis. *Frontiers in Psychology, 16*, Article 1624975. https://doi.org/10.3389/fpsyg.2025.1624975

Tejedor, S., & Vilà, P. (2021). Exo journalism: A conceptual approach to a hybrid formula between journalism and artificial intelligence. *Journalism and Media*. https://doi.org/10.3390/journalmedia2040048

Thomas, R. J., Thomson, T. J., Cools, H., Venema, R., Toohey, O., Gardam, C., Strikovic, E., Riedlinger, M., & Burgess, J. (2026). Expecting humans, encountering machines: An expectancy violations theory approach to generative AI in journalism. *Journalism Studies*. https://doi.org/10.1080/1461670X.2026.2680642

Toff, B., & Simon, F. M. (2024). “Or they could just not use it?”: The dilemma of AI disclosure for audience trust in news. *The International Journal of Press/Politics, 30*, 881–903. https://doi.org/10.1177/19401612241308697

Uysal, E., Alavi, S., & Bezençon, V. (2022). Trojan horse or useful helper? A relationship perspective on artificial intelligence assistants with humanlike features. *Journal of the Academy of Marketing Science, 50*, 1153–1175. https://doi.org/10.1007/s11747-022-00856-9

Valenzuela, S., Bachmann, I., Borah, P., & Solís Valdés, N. (2026). The effects of generative AI in news on media credibility and selectivity: Evidence from a conjoint experiment in Chile. *Digital Journalism*. https://doi.org/10.1080/21670811.2026.2649018

Venkatesh, V., Morris, M. G., Davis, G. B., & Davis, F. D. (2003). User acceptance of information technology: Toward a unified view. *MIS Quarterly, 27*(3), 425–478. https://doi.org/10.2307/30036540

van Dalen, A. (2019). Journalism, trust, and credibility. In K. Wahl-Jorgensen & T. Hanitzsch (Eds.), *The handbook of journalism studies* (pp. 356–371). Routledge. https://doi.org/10.4324/9781315167497-23

Vziatysheva, V. (2026). How users interact with algorithmic platforms to find political information. University of Bern.

Vziatysheva, V., & Kliegl, R. (2026). Discussing politics with a chatbot: How political beliefs shape prompt formulation for generative AI. arXiv. https://doi.org/10.48550/arXiv.2611.01153

Waddell, T. F. (2018). A robot wrote this? How perceived machine authorship affects news credibility. *Digital Journalism, 6*(2), 236–255. https://doi.org/10.1080/21670811.2017.1384319

Wang, S., & Huang, G. (2024). The impact of machine authorship on news audience perceptions: A meta-analysis of experimental studies. *Communication Research, 51*, 815–842. https://doi.org/10.1177/00936502241229794

Wasserman, H. (2019). Relevance, resistance, resilience: Journalism’s challenges in a global world. *Journalism, 20*(1), 229–232. https://doi.org/10.1177/1464884918809290

Winner, L. (1980). Do artifacts have politics? *Daedalus, 109*(1), 121–136.

Zagorulko, D., Horska, K., & Zhelikhovska, N. (2025). (Un)necessary interaction: Audience perceptions of interactivity in digital media. *Journalism and Media*. https://doi.org/10.3390/journalmedia6030153

Zhang, R., & Wu, Q. (2024). Impact of using virtual avatars in educational videos on user experience. *Scientific Reports, 14*. https://doi.org/10.1038/s41598-024-56716-9

Zhang, Z., Zhang, X., & Chen, L. (2021). Informing the design of a news chatbot. In *Proceedings of the 21st ACM International Conference on Intelligent Virtual Agents*. ACM. https://doi.org/10.1145/3472306.3478358

Zoizner, A., Matthes, J., Corbu, N., de Vreese, C. H., Esser, F., Koc-Michalska, K., Schemer, C., Theocharis, Y., & Zilinsky, J. (2025). Can AI-attributed news challenge partisan news selection? Evidence from a conjoint experiment. *The International Journal of Press/Politics*. https://doi.org/10.1177/19401612251342679